\documentclass[letterpaper]{article}
\usepackage{aaai2027}
\usepackage[hyphens]{url}
\usepackage{graphicx}
\usepackage{natbib}
\usepackage{caption}
\usepackage{booktabs}
\usepackage{multirow}
\usepackage{array}
\usepackage{amssymb}

\title{SAM2Seq: Object-Aware Multi-Path Reasoning for Few-Shot Medical Image Segmentation}
\author{
    Zijie Shen\textsuperscript{\rm 1},
    Aiwen Liu\textsuperscript{\rm 2},
    Chengguang Zhu\textsuperscript{\rm 2}\corresponding
}
\affiliations{
    \textsuperscript{\rm 1}University of Electronic Science and Technology of China, Chengdu, 611731, Sichuan, China\\
    \textsuperscript{\rm 2}Micro-Intelligence, Shanghai, 201100, China\\
    \{shen.shenzijie795, nevereverinsomnia, chengguang.zhusjtu\}@gmail.com
}

\begin{document}

\maketitle

\begin{abstract}
Few-shot medical image segmentation (FSMIS) aims to segment target structures using limited annotated support examples. In training-free 1-way 1-shot sequence segmentation, however, a single support image must guide an entire query volume despite cross-subject variation and similar anatomical structures. Although SAM2's memory mechanism naturally fits sequential segmentation by exploiting inter-slice continuity, under such an ambiguous situation, its greedy single-path propagation can be misled by anatomically distinct yet visually similar structures, resulting in distractor-dominated suppression and confused target representation. To address these limitations, we propose SAM2Seq, a training-free object-aware multi-path reasoning framework. Object-aware Multi-path Construction preserves separate SAM2 memory paths for distinct object hypotheses instead of prematurely committing to one prediction.  Multimodal Large Language Model (MLLM)-guided Path Selection then resolves the resulting path-level ambiguity by comparing representative frames and identifying the hypothesis most consistent with the support-specified anatomy. Finally, Distractor-aware Bidirectional Path Reconstruction propagates from reliable anchors while rejecting proposals aligned with competing paths, producing coherent sequence masks. Experiments on eleven tasks across abdominal MRI, abdominal CT, and cardiac MRI datasets achieve an overall mean Dice of 83.74\%. SAM2Seq outperforms the strongest training-based and training-free baselines by 5.21 and 12.46 percentage points, respectively, demonstrating robust training-free segmentation across anatomical structures and imaging modalities.
\end{abstract}

\section{Introduction}

\begin{figure}[!t]
  \centering
  \includegraphics[width=1\columnwidth]{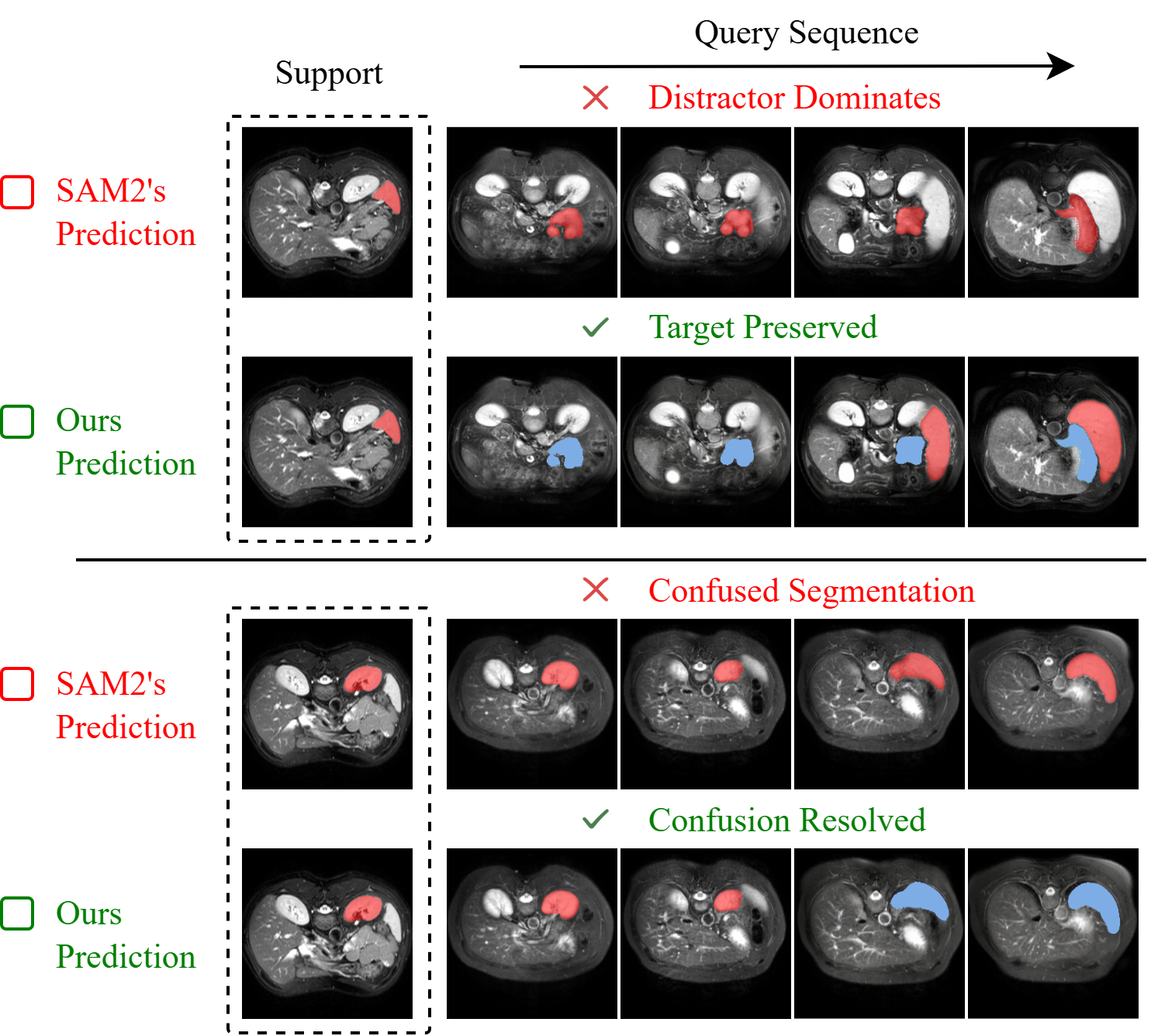}
  \caption{
  The motivation of our method. Directly applying SAM2 can lead to two typical failure modes: distractor-dominated suppression, where a support-similar non-target region suppresses the true target, and confused target representation, where anatomically similar structures are incorrectly associated and jointly segmented. The red regions denote the segmentation results of different methods, whereas our method disentangles distinct object hypotheses via multi-path reasoning, as highlighted in blue.
  }
  \label{fig:strategy}
\end{figure}

Few-shot medical image segmentation (FSMIS) focuses on identifying anatomical structures or lesions with only a limited number of annotated support samples~\cite{limReviewFewshotImage2025,dissanayakeFewshotLearningMedical2026a,guharoySqueezeExciteGuided2020a,hansenAnomalyDetectioninspiredFewshot2022a,tangRecurrentMaskRefinement2021}. It is particularly appealing for medical imaging applications, where obtaining pixel-level annotations requires substantial clinical expertise and annotation effort~\cite{maSegmentAnythingMedical2024b,MedSAM2,xieSAMFewshotFinetuning2024,lengSelfSamplingMetaSAM2024}. Nevertheless, large variations caused by different patients, acquisition devices, and imaging protocols may lead to significant appearance discrepancies within the same anatomical category, whereas distinct structures can exhibit similar visual patterns, making robust support--query matching highly challenging~\cite{tengSingularPrototypePrototype2024a,tangFewshotMedicalImage2025,difd,huangVectorQuantization2023,boFocusBackground2026,liSDFSMIS2026}. In this work, we consider a more challenging training-free 1-way 1-shot setting, where an entire query sequence is segmented using only a single annotated support image, while the target structure appears only within a short contiguous interval of the sequence.

Without task-specific optimization, existing training-free FSMIS approaches generally establish a pipeline by combining several pretrained vision models~\cite{zhangPersonalizeSegmentAnything2023,he2025fewshotadaptationtrainingfreefoundation,zhuMAUPTrainingfreeMulticenter2026}. Specifically, they typically extract visual representations from support and query images using a shared feature encoder, such as DINOv2~\cite{oquab2024dinov2learningrobustvisual}, and perform feature-level correspondence estimation between the annotated support region and query images to derive spatial prompts for SAM-based segmentation~\cite{kirillovSegmentAnything2023a,raviSAM2Segment2024a}. However, such approaches mainly regard SAM2 as a prompt-conditioned segmentation model, while underutilizing its inherent capability of maintaining object identity and propagating segmentation information through memory across sequential frames~\cite{raviSAM2Segment2024a}. This raises an important question: \textit{whether SAM2's native object propagation mechanism can be directly leveraged for training-free FSMIS, thereby avoiding the reliance on intermediate prompt generation}.

Directly applying SAM2 to FSMIS remains non-trivial, as the target structure typically appears only within a short contiguous interval of the query sequence, while anatomically distinct regions may share similar visual patterns. As shown in Figure \ref{fig:strategy}, our empirical observations reveal two typical failure modes. 1) Distractor-dominated suppression. When a visually similar non-target structure appears before the true target, SAM2 may mistakenly identify it as the target and encode it into memory. The corrupted memory then propagates the wrong object identity across subsequent slices, suppressing the true target when it appears later. 2) Confused target representation. Different anatomical structures may exhibit similar appearances to the support target while occurring at different locations in the sequence. Since SAM2 relies on memory-conditioned object association for propagation, it may incorrectly associate these structures into a single trajectory, producing visually consistent but anatomically incorrect sequence-level predictions.

These failures originate from SAM2's greedy single-path propagation mechanism, which immediately stores the current prediction into memory and relies on this single trajectory for subsequent inference~\cite{raviSAM2Segment2024a}. While effective for clearly defined and temporally continuous objects in video segmentation, this strategy is unreliable in FSMIS, where the support image only provides weak correspondence cues due to variations in subjects, scans, and anatomical positions~\cite{difd,tangFewshotMedicalImage2025,chengFewshotMedicalImage2024}. Moreover, medical images exhibit substantial heterogeneity~\cite{huAddressingDataHeterogeneity2025}, with different anatomical structures often sharing similar intensity distributions, textures, and boundary patterns~\cite{swinumamba,cvi}. Consequently, an incorrect target association can be written into memory and continuously reinforced during propagation, making recovery of the true target increasingly difficult.

To address these limitations, we propose SAM2Seq, a training-free FSMIS framework with object-aware multi-path reasoning. Inspired by Multiple Hypothesis Tracking~\cite{reidAlgorithmTrackingMultiple1979, coxEfficientImplementationReids1996, kimMultipleHypothesisTracking2015}, we first introduce \textbf{Object-aware Multi-path Construction}, which assigns independent memory paths to different object hypotheses, reducing interference among visually similar structures and directly mitigating these SAM2 failure modes at the memory-propagation level. Since maintaining multiple hypotheses inevitably introduces path-level ambiguity, \textbf{Multimodal Large Language Model (MLLM)-guided Path Selection} is then used to identify the path most consistent with the support-specified anatomy. Finally, we propose \textbf{Distractor-aware Bidirectional Path Reconstruction}, which leverages high-confidence anchors from the selected path together with distractor cues from alternative paths to reconstruct complete target trajectories while suppressing erroneous propagation.
 
Our contributions can be summarized as follows:

\begin{itemize}
     \item We reveal the limitations of directly applying SAM2 to FSMIS, where weak and indirect support cues and anatomical similarity can cause distractor-dominated suppression and confused target representations.

    \item We propose an object-aware multi-path construction strategy that maintains multiple segmentation hypotheses, alleviating premature commitment caused by SAM2's greedy single-path propagation.

    \item We introduce MLLM-guided path selection and distractor-aware bidirectional path reconstruction to identify the correct anatomical path and reconstruct dense sequence-level segmentation.
\end{itemize}

\section{Related Work}

\subsection{Few-shot Segmentation}

\begin{figure*}[!t]
  \centering
  \includegraphics[width=1\textwidth]{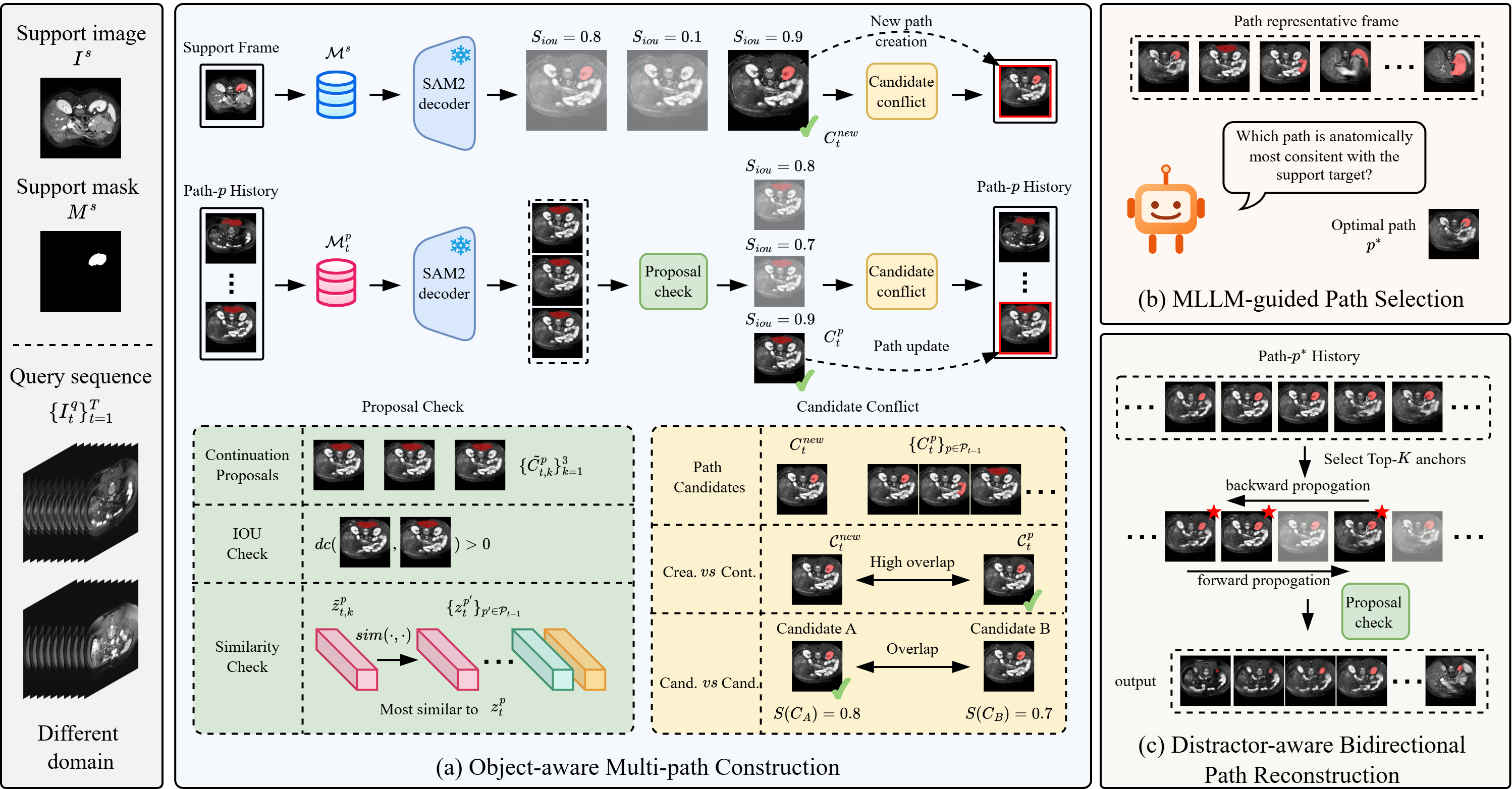}
\caption{
Overview of the proposed framework.
(a) Object-aware Multi-path Construction. New-path candidates are generated from the support memory, while continuation candidates are propagated from path-specific memories. Proposal checking and candidate conflict resolution are used to maintain object consistency and suppress redundant or conflicting paths.
(b) MLLM-guided Path Selection. Each path is represented by its most support-consistent frame, and the MLLM selects the path that best matches the target anatomy.
(c) Distractor-aware Bidirectional Path Reconstruction. Top$K$ predictions from the selected path are used as anchors for bidirectional propagation, producing dense sequence masks while reducing distractor interference.
}
  \label{fig:main}
\end{figure*}

Few-shot image segmentation (FSS) focuses on transferring segmentation knowledge to novel targets with only a limited number of annotated examples. Existing methods can be generally divided into training-based and training-free paradigms. Training-based approaches usually establish support--query relationships through episodic optimization, exploring strategies such as prototype learning, feature interaction, and query-aware representation enhancement \cite{wangPANetFewshotImage2019a,ouyangSelfsupervisedLearningFewshot2022,shenQNetQueryInformedFewShot2022,chengFewshotMedicalImage2024,tengSingularPrototypePrototype2024a,tangFewshotMedicalImage2025,difd,wuDualContrastiveLearning2022a,dingCycleResemblanceAttention2023,shenDualguidedPrototypeAlignment2024,zhuPartitionamedicalimageExtractingMultiple2024,huangPrototypeguidedGraphReasoning2025}. Despite their strong performance, these methods rely on task-specific training and may experience degraded generalization when encountering significant domain variations. Alternatively, training-free approaches exploit large-scale pretrained foundation models to perform few-shot transfer without additional optimization \cite{he2025fewshotadaptationtrainingfreefoundation,11021654}. Most existing methods generate segmentation prompts by measuring visual correspondence between support and query images \cite{zhangPersonalizeSegmentAnything2023,ayzenbergProtoSAMOneShotMedical2024,liuMatcherSegmentAnything2024,xu2024sammpaapplyingsamfewshot}. Recent works further investigate more effective support--query alignment, prompt generation strategies, and prompt refinement mechanisms to improve segmentation reliability \cite{maoOnePolypIdentifies2025,zu2025rethinkingfewshotmedicalimage,zhuMAUPTrainingfreeMulticenter2026,liuSynPoBoostingTrainingfree2026}. However, these methods primarily follow a prompt-driven paradigm and overlook SAM2's inherent capability of object association and memory-based propagation in sequential segmentation.

\subsection{MLLM-based Segmentation}

Recent advances in MLLMs have introduced reasoning-driven segmentation paradigms, where segmentation is formulated as a multi-step process involving target understanding, region localization, tool execution, and iterative refinement. Existing studies have explored such frameworks for image and video segmentation through keyframe reasoning, candidate region selection, multi-agent collaboration, and reasoning-reflection strategies \cite{kao2026cotrvszeroshotchainofthoughtreasoning,jiang2026referagentcollaborativemultiagentreasoning,hao2026segagenttesttimemultimodalreasoning}. These reasoning capabilities have also been extended to biomedical image analysis, where MLLMs are employed to coordinate segmentation tools, evaluate intermediate predictions, and refine segmentation results iteratively \cite{jiang2026ibisagentreinforcingpixellevelvisual,liu2026medsamagentempoweringinteractivemedical,ge2026understandinghumanperspectivemultiagent}.

\section{Method}

\subsection{Task Definition}

Given an annotated support image--mask pair
$(I^s, M^s)$ and a query sequence
$\{I^q_t\}_{t=1}^{T}$,
training-free 1-way 1-shot medical image segmentation aims to predict
the corresponding query mask sequence
$\{M^q_t\}_{t=1}^{T}$
without task-specific training.

\subsection{Overall Architecture}

As shown in Figure~\ref{fig:main}, SAM2Seq decomposes training-free FSMIS into three complementary stages: Object-aware Multi-path Construction, MLLM-guided Path Selection, and Distractor-aware Bidirectional Path Reconstruction. The first stage maintains multiple object-aware paths to alleviate error accumulation in sequential propagation. The second identifies the path most consistent with the support target, and the third recovers the complete query sequence while suppressing interference from similar structures. Together, these stages enable reliable sequence segmentation without task-specific training.

\subsubsection{Object-aware Multi-path Construction}
\label{omc}

As discussed above, directly applying SAM2 to FSMIS is unreliable due to its greedy single-path propagation. Therefore, we introduce Object-aware Multi-path Construction, as illustrated in Figure~\ref{fig:main}(a), which maintains multiple object-level path hypotheses during query sequence propagation.

Given the support image-mask pair $(I^s, M^s)$ and the query sequence $\{I_t^q\}_{t=1}^{T}$, we first use the frozen SAM2 image encoder to extract visual features for the support image and all query slices, denoted by $F^s$ and $\{F_t^q\}_{t=1}^{T}$, respectively. At each query slice $t$, our construction contains two parallel operations: creating a new path from the support memory and continuing existing paths from their path-specific memories. The resulting candidates are then updated through object-aware conflict resolution.

\paragraph{New-path Creation.}

To discover potential target appearances that may not be covered by existing paths, we create a support-conditioned candidate at each query slice. Specifically, the support feature and mask are encoded into a SAM2 memory bank $\mathcal{M}^s = \Phi\left(\{(F^s, M^s)\}\right)$, where $\Phi(\cdot)$ denotes the SAM2 memory encoding process. Conditioned on $\mathcal{M}^s$, the SAM2 decoder produces three mask proposals $\{\tilde{C}_{t,k}^{\mathrm{new}}\}_{k=1}^{3}=\Psi(F_t^q, \mathcal{M}^s)$, where $\Psi(\cdot)$ denotes SAM2 mask decoding with memory attention. Each proposal is associated with a predicted mask-IoU score, and the highest-scoring proposal is selected as the new-path candidate:

\begin{equation}
C_t^{\mathrm{new}}
=
\arg\max_{\tilde{C}_{t,k}^{\mathrm{new}}}
S_{\mathrm{iou}}(\tilde{C}_{t,k}^{\mathrm{new}}).
\end{equation}
This operation allows the framework to introduce new hypotheses when support-similar anatomical structures appear in the query sequence.

\paragraph{Existing-path Continuation.}

Meanwhile, each active path is propagated independently using its own memory. Let $\mathcal{P}_{t-1}$ denote the active paths before processing slice $t$. For each path $p \in \mathcal{P}_{t-1}$, a path-specific memory is constructed from historical predictions:
\begin{equation}
\mathcal{M}_{t}^{p}
=
\Phi\left(\{(F_i^q, \hat{M}_i^{q,p})\}_{i \in \mathcal{I}^{p}_{t-1}}\right),
\end{equation}
where $\hat{M}_i^{q,p}$ denotes the prediction of path $p$ at slice $i$, and $\mathcal{I}^{p}_{t-1}$ denotes the historical slices used for memory construction. Based on this memory, SAM2 generates continuation proposals:
\begin{equation}
\{\tilde{C}_{t,k}^{p}\}_{k=1}^{3}
=
\Psi(F_t^q, \mathcal{M}_{t}^{p}).
\end{equation}

To maintain object consistency, proposals are filtered using spatial continuity and path-specific appearance similarity. Candidates without spatial overlap with the previous prediction of path $p$ are first removed. For the remaining candidates, we extract the prototype of the current path and candidate using masked average pooling (MAP):

\begin{equation}
z_t^p
=
\mathrm{MAP}(F_{n(p,t)}^q, \hat{M}_{n(p,t)}^{q,p}),
\qquad
\tilde{z}_{t,k}^{p}
=
\mathrm{MAP}(F_t^q, \tilde{C}_{t,k}^{p}),
\end{equation}
where $n(p,t)$ denotes the temporally nearest historical slice of path $p$ that contains a valid object prediction. A proposal is retained only when it is more similar to its own path prototype than to other path prototypes:
\begin{equation}
\mathrm{sim}(\tilde{z}_{t,k}^{p}, z_t^p)
\geq
\mathrm{sim}(\tilde{z}_{t,k}^{p}, z_t^{p'}),
\quad
\forall p' \neq p,
\end{equation}
where $\mathrm{sim}(\cdot,\cdot)$ denotes cosine similarity. Among the retained proposals, the one with the highest predicted IoU score is selected as the continuation candidate $C_t^{p}$.

\paragraph{Object-aware Path Update.}

After new-path creation and existing-path continuation, we obtain candidate masks at slice $t$, including the new-path candidate $C_t^{\mathrm{new}}$ and continuation candidates $\{C_t^p\}_{p \in \mathcal{P}_{t-1}}$. The objective of path update is to remove redundant candidates and resolve conflicts while preserving distinct object hypotheses.

To evaluate candidates with respect to the support target, we first compute the support prototype $z^s = \mathrm{MAP}(F^s, M^s)$. The support-conditioned score of a candidate mask $C$ is defined as $S(C)=\mathrm{MAP}\left(\mathrm{sim}(z^s, F_t^q), C\right)$.

The conflict resolution is performed in two stages. First, to prevent duplicate path creation, the new-path candidate is compared with existing continuation candidates. If $\max_{p \in \mathcal{P}_{t-1}}\mathrm{dc}(C_t^{\mathrm{new}}, C_t^p) > \tau_h$, the new-path candidate is suppressed since the corresponding object is already represented by an existing path.

Second, remaining candidates are collected as $\mathcal{C}_t=\{C_t^{\mathrm{new}}\}_{\mathrm{valid}}\cup\{C_t^p \mid p \in \mathcal{P}_{t-1}\}$. For two candidates $C_a, C_b \in \mathcal{C}_t$, if $\mathrm{dc}(C_a, C_b) > \tau_l$, they are considered competing predictions. In this case, only the candidate with higher support-conditioned score is retained:
\begin{equation}
C^*
=
\arg\max_{C \in \{C_a, C_b\}} S(C).
\end{equation}

After conflict resolution, surviving continuation candidates are appended to their corresponding paths, while a surviving new-path candidate is used to initialize a new path. This update strategy reduces redundant path creation, resolves candidate conflicts, and preserves diverse anatomical hypotheses for subsequent path selection.

\subsubsection{MLLM-guided Path Selection}

Although the multi-path construction preserves multiple plausible object hypotheses, it also introduces ambiguity in identifying the target path. To resolve this issue, we employ an MLLM-guided path selection strategy. Since directly providing all frames from all candidate paths is inefficient and may introduce redundant or unreliable information, each path is first represented by a single representative frame, followed by sequential pairwise comparison.

For each path $p$, the frame whose prediction is most similar to the support target is selected as its representative frame:
\begin{equation}
t^p = \arg\max_{t \in \mathcal{T}^p} \mathrm{sim}(\mathrm{MAP}(F^q_t, \hat{M}^{q,p}_t), z^s),
\end{equation}
where $\mathcal{T}^p$ denotes the frames containing valid predictions from path $p$, and $\hat{M}_{t^p}^{q,p}$ is the corresponding prediction.

The candidate paths are then compared sequentially according to their appearance order in the query sequence. Specifically, for two paths $(p_i, p_j)$, the MLLM receives the support image-mask pair and their representative image-prediction pairs:
\begin{equation}
\hat{p} = \mathrm{MLLM}\!\left(\mathcal{Q},\; (I^s, M^s),\; (I_{t^{p_i}}^q, \hat{M}_{t^{p_i}}^{q,p_i}),\; (I_{t^{p_j}}^q, \hat{M}_{t^{p_j}}^{q,p_j})\right),
\end{equation}
where $\mathcal{Q}$ denotes the comparison prompt, and $\hat{p} \in \{p_i, p_j\}$ denotes the path selected by the MLLM. The selected path is retained as the current winner and compared with the next candidate until all paths are evaluated. The final remaining path is selected as the optimal path.

\subsubsection{Distractor-aware Bidirectional Path Reconstruction}

After selecting the optimal path, the remaining challenge is to recover the complete query sequence. Directly propagating the selected path with SAM2 may still suffer from target drift, as visually similar distractors can be incorporated into memory during long-range propagation. Therefore, we introduce Distractor-aware Bidirectional Path Reconstruction, which leverages reliable predictions from the selected path as anchors and suppresses distractor interference during sequence propagation.

Given the selected path $p^*$, we first identify reliable anchor frames according to their similarity with the support target. Specifically, the anchor frames are selected by:
\begin{equation}
\mathcal{A} = \mathrm{Top}K_{t \in \mathcal{T}^{p^*}}\, \mathrm{sim}(\mathrm{MAP}(F^q_t, \hat{M}^{q,p^{*}}_t), z^s).
\end{equation}

The query sequence is then reconstructed through bidirectional propagation. Starting from the selected anchors, SAM2 propagates in both forward and backward directions to generate predictions for all query slices. During propagation, each SAM2 proposal is further filtered by distractor-aware consistency. Specifically, the proposal is compared with the prototype of $p^*$ and competing distractor paths. A proposal is retained only when it is more similar to the target path:
\begin{equation}
\mathrm{sim}(z^{\mathrm{proposal}}, z_t^{p^*}) \geq \mathrm{sim}(z^{\mathrm{proposal}}, z_t^{p'}), \quad \forall p' \neq p^*.
\end{equation}

This constraint prevents propagated predictions from drifting toward visually similar distractors and ensures that the reconstructed sequence remains consistent with the selected target. Finally, the filtered predictions from both propagation directions are combined to obtain the complete query sequence segmentation.

\section{Experiments}

\subsection{Experimental Setup}

\subsubsection{Datasets}
We evaluate SAM2Seq on eleven segmentation tasks from three public medical image datasets, covering abdominal and cardiac structures in CT and MRI.

\textbf{Abd-MRI.} The abdominal MRI dataset is from the ISBI 2019 Combined Healthy Abdominal Organ Segmentation (CHAOS) Challenge~\cite{kavurCHAOSChallengeCombined2021b}. We evaluate four organs: spleen, liver, left kidney (LK), and right kidney (RK).

\textbf{Abd-CT.} The abdominal CT dataset is from the MICCAI 2015 Multi-Atlas Abdomen Labeling Challenge~\cite{landman2015miccai}. The same organs are evaluated as in Abd-MRI.

\textbf{Card-MRI.} The cardiac MRI dataset is from the MICCAI 2019 Multi-Sequence Cardiac MRI Segmentation Challenge~\cite{zhuangMultivariateMixtureModel2019a}. We evaluate three cardiac structures: left ventricular myocardium (LV-MYO), left ventricular blood pool (LV-BP), and right ventricle (RV).

\subsubsection{Implementation Details}

We follow the 1-way 1-shot FSMIS setting and perform five-fold cross-validation at the volume level~\cite{difd}. For each fold, training-based approaches are optimized on the remaining four folds and tested on the selected fold. For each target structure, the central slice of its positive interval in the first test volume is provided as the support image--mask pair, while the remaining volumes are used as query cases. The final results are reported by averaging over all folds. All slices are resized to $256 \times 256$, replicated to three channels, and evaluated with the Dice score.

For SAM2Seq, we use SAM2-Large as the default backbone and extract features via its frozen image encoder. We empirically set $\tau_h = 0.8$ and $\tau_l = 0.2$ for conflict resolution, employ Qwen3.5-27B~\cite{qwen3.5} via the OpenAI API for path selection, and use 4 reconstruction anchors. All experiments run on two NVIDIA RTX 3090 GPUs with the same settings across datasets unless noted.

\subsubsection{Comparison Methods and Protocols}
We evaluate SAM2Seq against existing training-based and training-free FSMIS approaches, together with recent MLLM-driven segmentation agents. All MLLM-based methods are evaluated without task-specific fine-tuning. For IBISAgent~\cite{jiang2026ibisagentreinforcingpixellevelvisual}, we use their publicly available pretrained models. Since the agent is not designed for sequences, we select the middle slice of the target sequence as input for segmentation and use SAM2 to propagate the resulting mask throughout the entire sequence. Additional details on prompts and inference configurations are included in the Appendix.

\subsection{Comparison with SAM2 Across Model Sizes}

\begin{table}[!t]
\centering
\setlength{\tabcolsep}{4pt}

\begin{tabular}{lccccc}
\toprule
Method & RK & LK & Liver & Spleen & Mean \\
\midrule
SAM2-T$^{\dagger}$       & 58.3 & 48.4 & 67.9 & 55.0 & 57.4 \\
SAM2-T$^{\ddagger}$      & 24.1 & 23.7 & 32.4 & 44.3 & 31.1 \\
SAM2Seq-T                & 85.4 & 72.7 & 82.4 & 69.1 & 77.4 (20.0$\uparrow$) \\
\addlinespace[2pt]
SAM2.1-T$^{\dagger}$     & 62.9 & 39.4 & 69.8 & 53.2 & 56.3 \\
SAM2.1-T$^{\ddagger}$    & 44.3 & 29.8 & 63.3 & 50.7 & 47.0 \\
SAM2.1Seq-T              & 86.9 & 81.8 & 79.8 & 82.6 & 82.8 (26.5$\uparrow$) \\
\midrule
SAM2-S$^{\dagger}$       & 60.4 & 43.1 & 69.9 & 55.8 & 57.3 \\
SAM2-S$^{\ddagger}$      & 37.1 & 37.1 & 26.6 & 56.9 & 39.4 \\
SAM2Seq-S                & 85.6 & 87.4 & 65.8 & 66.0 & 76.2 (18.9$\uparrow$) \\
\addlinespace[2pt]
SAM2.1-S$^{\dagger}$     & 66.4 & 52.4 & 72.1 & 56.3 & 61.8 \\
SAM2.1-S$^{\ddagger}$    & 67.6 & 50.5 & 27.3 & 56.6 & 50.5 \\
SAM2.1Seq-S              & 86.8 & 80.4 & 76.0 & 74.4 & 79.4 (17.6$\uparrow$) \\
\midrule
SAM2-B$^{\dagger}$       & 65.6 & 49.6 & 74.7 & 61.1 & 62.7 \\
SAM2-B$^{\ddagger}$      & 39.9 & 36.2 & 64.0 & 36.3 & 44.1 \\
SAM2Seq-B                & 86.1 & 83.4 & 80.3 & 73.7 & 80.9 (18.2$\uparrow$) \\
\addlinespace[2pt]
SAM2.1-B$^{\dagger}$     & 57.2 & 43.7 & 70.7 & 56.5 & 57.0 \\
SAM2.1-B$^{\ddagger}$    & 57.3 & 34.5 & 63.4 & 57.7 & 53.2 \\
SAM2.1Seq-B              & 85.8 & 84.4 & 78.1 & 71.5 & 79.9 (22.9$\uparrow$) \\
\midrule
SAM2-L$^{\dagger}$       & 61.3 & 41.8 & 76.1 & 57.9 & 59.3 \\
SAM2-L$^{\ddagger}$      & 36.0 & 35.5 & 62.3 & 43.4 & 44.3 \\
SAM2Seq-L                & 90.9 & 89.7 & 82.7 & 79.1 & 85.6 (26.3$\uparrow$) \\
\addlinespace[2pt]
SAM2.1-L$^{\dagger}$     & 58.6 & 47.0 & 75.8 & 59.1 & 60.1 \\
SAM2.1-L$^{\ddagger}$    & 59.1 & 50.1 & 62.3 & 51.3 & 55.7 \\
SAM2.1Seq-L              & 90.8 & 82.1 & 82.0 & 84.3 & 84.8 (24.7$\uparrow$) \\
\bottomrule
\end{tabular}
\caption{Performance comparison on the Abd-MRI dataset across different SAM2 variants. $^{\dagger}$ denotes support-only independent-frame inference, and $^{\ddagger}$ denotes support-conditioned sequential propagation. }
\label{tab:sam2seq_ab_mri}
\end{table}

\begin{figure*}[!t]
  \centering
  \includegraphics[width=1\textwidth]{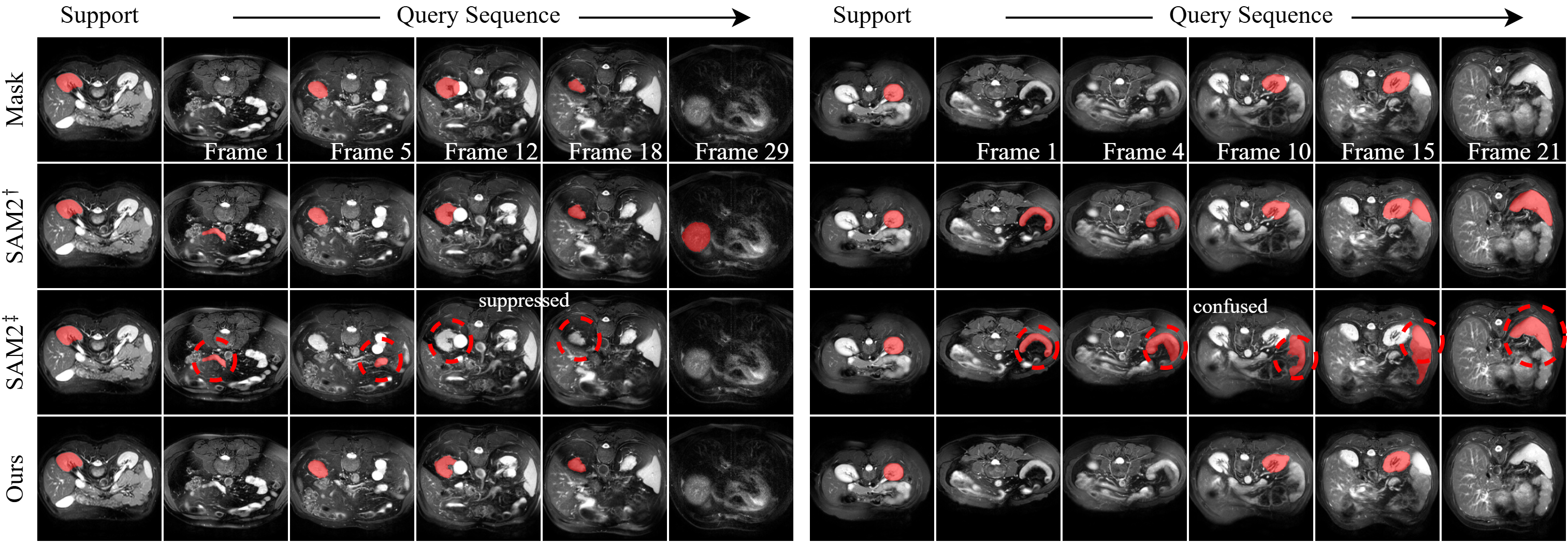}
\caption{
Qualitative comparison on the Abd-MRI dataset.
$^{\dagger}$ denotes support-only independent-frame inference, and $^{\ddagger}$ denotes support-conditioned sequential propagation.
The visualization highlights two typical SAM2 failure modes in FSMIS: distractor-dominated suppression, where SAM2$^{\ddagger}$ drifts to support-similar distractors and misses the true target, and confused target representation, where anatomically similar regions are jointly segmented.
By separating object hypotheses and selecting the anatomy-consistent path, SAM2Seq effectively mitigates both errors and produces coherent sequence-level predictions.
}
  \label{fig:chaos_sam}
\end{figure*}

We first evaluate whether SAM2Seq provides a general enhancement to the SAM2 family on Abd-MRI. SAM2Seq is applied to SAM2 and SAM2.1 across Tiny, Small, Base, and Large models, and compared with two direct adaptation protocols: support-only independent-frame inference ($^{\dagger}$), which segments each query slice using only the annotated support pair, and support-conditioned sequential propagation ($^{\ddagger}$), which directly propagates the support annotation through SAM2's native memory mechanism.

Table~\ref{tab:sam2seq_ab_mri} compares eight SAM2 and SAM2.1 variants. SAM2Seq improves mean Dice by 17.6--26.5 percentage points over each variant's stronger baseline. The gains are largest for SAM2.1-T (26.5 points) and SAM2-L (26.3 points). SAM2Seq-L has the highest mean Dice (85.6\%).

Figure \ref{fig:chaos_sam} further provides qualitative evidence. SAM2$^{\dagger}$ produces inconsistent slice-wise predictions, while SAM2$^{\ddagger}$ is easily attracted by support-similar non-target regions and reinforces errors through memory updates. In contrast, SAM2Seq yields anatomically coherent predictions across the query sequence, showing that its gains come not only from higher Dice scores, but also from better target identity preservation and distractor suppression.

\paragraph{Inference Cost.}
On Abd-MRI with SAM2-Large, SAM2Seq averaged 18.83\,s per volume with 11.05\,GiB of peak local GPU memory. SAM2$^{\ddagger}$ took 11.26\,s (1.93\,GiB) and SAM2$^{\dagger}$ took 9.46\,s (11.05\,GiB). Memory excludes the remote MLLM service. Multi-path construction and MLLM interaction took 5.53 and 3.44\,s per volume, respectively.

\subsection{Comparison with State-of-the-Art Methods}

\begin{table*}[!t]
    \centering
    \setlength{\tabcolsep}{5.5pt}
    \begin{tabular}{l|cccc|cccc|ccc|c}
    \hline

    \multirow{2}{*}{Method}
    & \multicolumn{4}{c|}{Abd-MRI}
    & \multicolumn{4}{c|}{Abd-CT}
    & \multicolumn{3}{c|}{Card-MRI}
    & \multirow{2}{*}{Mean} \\

    \cline{2-12}

    & RK & LK & Liver & Spleen
    & RK & LK & Liver & Spleen
    & LV-MYO & LV-BP & RV
    & \\

    \hline

    \multicolumn{13}{l}{\textit{Training-based Methods}} \\

    \hline

    ALPNet
    & 86.12 & 80.73 & 72.88 & 69.42
    & 74.10 & 74.81 & 74.36 & 78.42
    & 68.21 & 83.46 & \underline{81.62}
    & 76.74 \\

    ADNet
    & 82.34 & 75.67 & 70.86 & 75.78
    & 70.62 & 68.73 & 73.84 & 78.19
    & 64.82 & 86.35 & 78.06
    & 75.02 \\

    QNet
    & 83.08 & 76.11 & 75.06 & 76.31
    & 69.78 & 68.04 & 6.58 & 60.31
    & 66.38 & 88.72 & 78.84
    & 68.11 \\

    RPTNet
    & 81.95 & 75.32 & 68.24 & 75.48
    & 73.86 & \textbf{75.94} & 73.62 & 79.08
    & 65.71 & 87.18 & 79.43
    & 75.98 \\

    PGRNet
    & 87.18 & 82.74 & 72.41 & 73.59
    & 74.36 & \underline{75.21} & 77.43 & 78.04
    & 67.91 & 88.76 & 80.83
    & 78.04 \\

    GMRD
    & 83.26 & \underline{85.08} & 73.84 & 75.05
    & 66.12 & 69.83 & 76.84 & 75.16
    & 67.56 & \underline{89.41} & 81.18
    & 76.67 \\

    DSPNet
    & \underline{87.61} & 83.16 & 72.63 & 74.07
    & \underline{74.99} & 73.87 & 78.61 & \underline{79.64}
    & 65.34 & 87.21 & 80.26
    & 77.94 \\

    DIFD
    & 85.86 & 80.58 & 74.61 & \underline{76.74}
    & 74.89 & 74.81 & 78.95 & 79.41
    & \underline{68.29} & 88.47 & 81.21
    & \underline{78.53} \\

    \hline

    \multicolumn{13}{l}{\textit{Training-free Methods}} \\

    \hline

    PerSAM
    & 8.14 & 7.26 & 24.73 & 12.64
    & 5.11 & 4.83 & 23.94 & 13.68
    & 11.24 & 21.18 & 17.65
    & 13.67 \\

    Matcher
    & 59.72 & 51.31 & 56.84 & 54.18
    & 38.41 & 44.26 & 48.63 & 33.78
    & 37.83 & 51.22 & 47.17
    & 47.58 \\

    ProtoSAM
    & 73.48 & 68.72 & \underline{78.21} & 75.56
    & 63.88 & 62.47 & 81.96 & 64.72
    & 41.45 & 67.25 & 67.60
    & 67.75 \\

    MAUP
    & 75.68 & 71.89 & 63.91 & 60.77
    & 74.82 & 69.54 & 77.29 & 63.49
    & 61.03 & 85.21 & 80.44
    & 71.28 \\

    \hline

    \multicolumn{13}{l}{\textit{MLLM-based Methods}} \\

    \hline

    CoT-RVS
    & 47.86 & 76.20 & 67.54 & 70.91
    & 53.21 & 67.63 & 64.05 & 48.33
    & 24.21 & 40.78 & 30.96
    & 53.79 \\

    IBISAgent
    & 55.80 & 30.73 & 44.27 & 19.06
    & 58.01 & 16.87 & \underline{83.95} & 18.98
    & 34.80 & 79.05 & 51.03
    & 44.78 \\

    \textbf{SAM2Seq}
    & \textbf{90.92} & \textbf{89.75} & \textbf{82.70} & \textbf{79.13}
    & \textbf{75.05} & 71.66 & \textbf{85.62} & \textbf{90.78}
    & \textbf{78.08} & \textbf{89.68} & \textbf{87.80}
    & \textbf{83.74} \\

    \hline
    \end{tabular}
    \caption{Performance comparison on the Abd-MRI, Abd-CT, and Card-MRI datasets in terms of Dice. Methods are grouped into training-based FSMIS methods, training-free FSMIS methods, and MLLM-based segmentation agents.}
    \label{tab:sota_abd_mri_ct_cmr}
\end{table*}

Table~\ref{tab:sota_abd_mri_ct_cmr} presents the quantitative comparison across three datasets. SAM2Seq achieves the best overall performance, with a mean Dice of 83.74\%. Compared with the strongest training-based FSMIS method, DIFD, SAM2Seq improves the mean Dice by 5.21 percentage points (83.74\% vs. 78.53\%), while requiring no task-specific training. Compared with the best training-free FSMIS method, MAUP, the improvement further increases to 12.46 points (83.74\% vs. 71.28\%). SAM2Seq also significantly outperforms existing MLLM-based segmentation agents. Specifically, compared with CoT-RVS, the strongest MLLM-based baseline, SAM2Seq improves the mean Dice by 29.95 percentage points (83.74\% vs. 53.79\%), demonstrating the limitation of directly applying MLLM agents to sequential medical image segmentation. Beyond the overall improvement, SAM2Seq maintains consistently strong performance across different organs and imaging modalities. Qualitative comparisons and visual analyses are provided in the Appendix. These results demonstrate the strong generalization capability of SAM2Seq across diverse anatomical structures and imaging modalities in the training-free setting.

\subsection{Ablation Study}

We conduct ablation studies to analyze the contribution of different components in SAM2Seq. More ablation experiments and qualitative results are included in the Appendix.

\subsubsection{Effect of Path Selection Strategy}

\begin{table}[t]
    \centering
    \begin{tabular}{lccccc}
    \toprule
    Strategy & RK & LK & Liver & Spleen & Mean \\
    \midrule
    Similarity   & 90.92 & 76.69 & 77.50 & 83.84 & 82.24 \\
    Human        & 90.92 & 89.75 & 86.33 & 83.84 & 87.71 \\
    MLLM         & 90.92 & 89.75 & 82.70 & 79.13 & 85.62 \\     
    \bottomrule
    \end{tabular}
    \caption{Ablation on path selection strategies on Abd-MRI.}
    \label{tab:ablation_path_selection}
\end{table}

To validate the effectiveness of the proposed MLLM-guided path selection strategy, we compare it with a standard ``Prototype Similarity'' baseline, which selects paths based on feature-level similarity between candidate predictions and the support target. As shown in Table~\ref{tab:ablation_path_selection}, prototype similarity achieves a mean Dice of 82.24\%, lower than both Human selection and the proposed MLLM-guided strategy. Its performance degradation is more evident on ambiguous organs, such as LK and liver, with Dice scores of 76.69\% and 77.50\%, respectively, indicating that low-level visual similarity alone is insufficient for reliable path selection when different anatomical structures exhibit similar appearances. Human selection achieves the highest mean Dice of 87.71\%, serving as an upper bound and demonstrating that the multi-path construction process preserves effective target hypotheses. The proposed MLLM-guided selection obtains a competitive mean Dice of 85.62\%, approaching the human upper bound, demonstrating the benefit of incorporating anatomical reasoning for selecting reliable target paths under visual ambiguity.

\subsubsection{Effect of Path Reconstruction Strategy}
\begin{table}[t]
	\centering
	\begin{tabular}{lccccc}
		\toprule
		Strategy & RK & LK & Liver & Spleen & Mean \\
		\midrule
		w/o Recon. & 88.23 & 86.91 & 83.20 & 79.52 & 84.47 \\
		SAM2 IoU & 90.15 & 89.82 & 81.54 & 78.46 & 84.99 \\
		Similarity & 90.92 & 89.75 & 82.70 & 79.13 & 85.62 \\
		\bottomrule
	\end{tabular}
	\caption{Ablation study on bidirectional path reconstruction and anchor selection strategies on the Abd-MRI dataset.}
	\label{tab:ablation_rec_cons}
\end{table}

To validate the effectiveness of the proposed bidirectional path reconstruction strategy, we conduct an ablation study on the Abd-MRI dataset. As shown in Table~\ref{tab:ablation_rec_cons}, directly using the selected path without reconstruction achieves a mean Dice of 84.47\%, while introducing path reconstruction improves the performance to 85.62\%. This improvement indicates that bidirectional reconstruction can further refine the initial segmentation path and recover missing target information. We further compare different anchor selection strategies, including SAM2 internal IoU confidence and feature-level prototype similarity. The SAM2 IoU-based strategy obtains a mean Dice of 84.99\%, whereas similarity-based anchor selection achieves the best performance of 85.62\%. These results suggest that selecting reconstruction anchors based on target-aware similarity provides more reliable guidance than relying solely on confidence, yielding more accurate segmentation.

\subsubsection{Effect of MLLM Backbone}
\begin{table}[t]
	\centering
	\setlength{\tabcolsep}{5pt}
	\begin{tabular}{lccccc}
		\toprule
		MLLM & RK & LK & Liver & Spleen & Mean \\
		\midrule
		Qwen3.5-27B  & 90.92 & 89.75 & 82.70 & 79.13 & 85.62 \\
		Qwen3.6-Plus & 90.92 & 85.07 & 82.70 & 79.13 & 84.46 \\
		Qwen3.7-Max  & 90.92 & 85.07 & 82.70 & 83.84 & 85.63 \\
		\bottomrule
	\end{tabular}
	\caption{Ablation on MLLM backbones on Abd-MRI.}
	\label{tab:ablation_mllm_backbone}
\end{table}

To assess robustness to MLLM backbone choice, we compare three Qwen models on Abd-MRI with all other settings fixed. As shown in Table~\ref{tab:ablation_mllm_backbone}, Qwen3.5-27B, Qwen3.6-Plus, and Qwen3.7-Max achieve mean Dice scores of 85.62\%, 84.46\%, and 85.63\%, respectively, suggesting that SAM2Seq is robust to backbone choice among the tested Qwen models.

\section{Conclusion}

In this work, we propose SAM2Seq, a training-free FSMIS framework based on Object-aware Multi-path Reasoning. Specifically, we introduce Object-aware Multi-path Construction to generate multiple candidate paths from the query sequence, allowing ambiguous objects to be separated and preserving diverse target hypotheses. It then employs MLLM-guided Path Selection to identify the path that best matches the support-specified anatomy, followed by Distractor-aware Bidirectional Path Reconstruction to recover complete target trajectories while suppressing erroneous propagation. Extensive experiments on eleven FSMIS tasks across three datasets demonstrate that SAM2Seq overall outperforms existing training-based, training-free, and MLLM-based approaches, achieving robust generalization across diverse anatomical structures and imaging modalities.

\section*{Acknowledgments}
This work was supported in part by the Jiangsu Province High-Level Innovative Entrepreneurial Talent Introduction Plan, the Changzhou Longcheng Talent Program under Grant No. CQ20250117, and the National Natural Science Foundation of China under Grant No. 62371283.

\bibliography{aaai2027}

\appendix

\twocolumn[
\begin{@twocolumnfalse}
    \begin{center}
        {\LARGE\bfseries
        Appendix to ``SAM2Seq: Object-Aware Multi-Path Reasoning for Few-Shot Medical Image Segmentation''\par}
    \end{center}

    \vspace{1em}
\end{@twocolumnfalse}
]

\section{More Qualitative Analysis}

\begin{figure}[!t]
  \centering
  \includegraphics[width=1\linewidth]{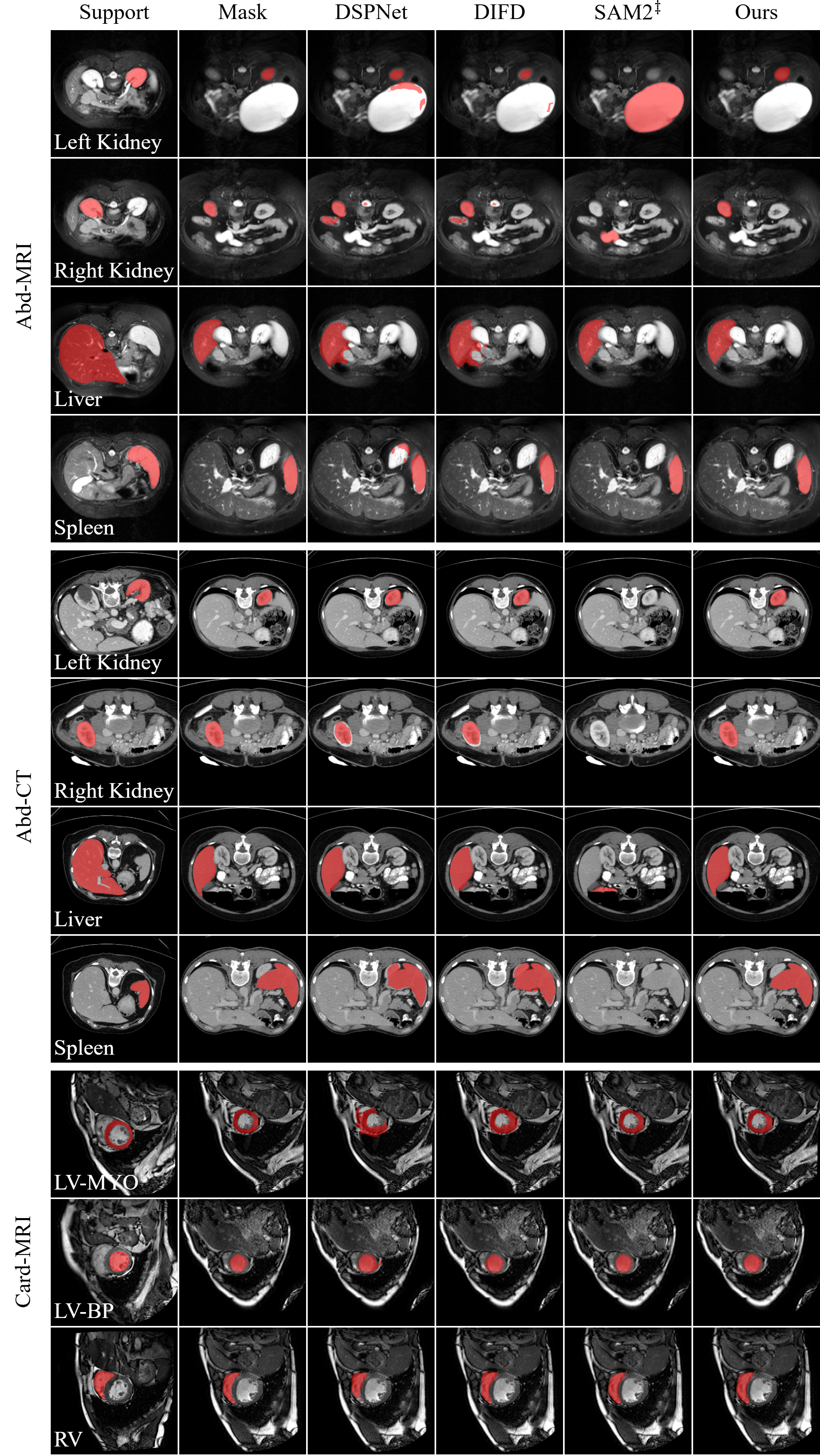}
\caption{Qualitative comparison on the Abd-MRI, Abd-CT, and Card-MRI datasets.}
  \label{fig:sota}
\end{figure}
\subsection{Comparison with State-of-the-Art Methods}

Figure~\ref{fig:sota} presents qualitative comparisons on all eleven segmentation tasks across the Abd-MRI, Abd-CT, and Card-MRI datasets. We compare SAM2Seq with two representative training-based FSMIS methods, DSPNet and DIFD, as well as a direct SAM2 baseline using support-conditioned sequential propagation. Compared with DSPNet and DIFD, SAM2Seq produces segmentation boundaries that better conform to the target anatomy and is less likely to leak into adjacent regions with similar appearances. In contrast, direct SAM2 propagation is susceptible to distractors accumulated in memory, which can cause anatomically incorrect segmentation or missing target regions. By preserving alternative object hypotheses and suppressing distractor-driven propagation, SAM2Seq maintains the target identity more reliably and produces more complete and accurate masks across anatomical structures and imaging modalities.

\subsection{Effect of Path Selection Strategy}
\begin{figure}[!t]
  \centering
  \includegraphics[width=1\linewidth]{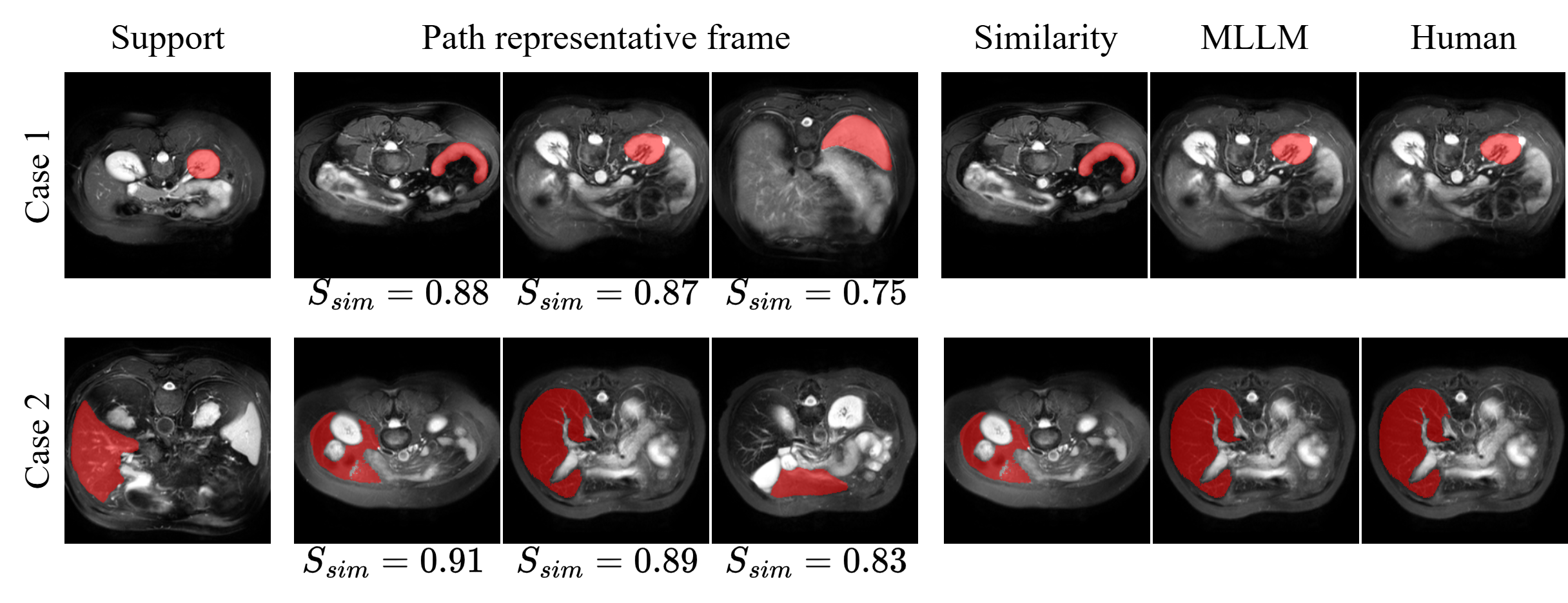}
\caption{Qualitative comparison of path selection strategies on the Abd-MRI dataset. For visual clarity, the left part displays only the representative frames of the top three candidate paths that exhibit the highest prototype similarity to the support target. The right part illustrates the final path selection results yielded by different strategies.}
  \label{fig:ab_pss}
\end{figure}

Figure~\ref{fig:ab_pss} provides qualitative comparisons of different path selection strategies on two representative Abd-MRI cases, corresponding to the left kidney and liver. In both cases, the path with the highest prototype similarity does not correspond to the target anatomy specified by the support mask. Consequently, the similarity-based strategy selects an incorrect path, and this erroneous target identity is inherited by the subsequent sequence-level propagation, degrading the segmentation results throughout the query volume. In contrast, the MLLM compares the support target with the representative frames from different candidate paths and reasons about their anatomical consistency. It correctly rejects the visually similar distractor paths and selects the same target-consistent paths as human selection in both cases. These examples demonstrate that low-level feature similarity alone is insufficient for resolving path ambiguity, whereas MLLM-guided path selection provides more reliable anatomical discrimination and prevents path selection errors from affecting the complete FSMIS result.

\subsection{Effect of Path Reconstruction Strategy}
\begin{figure}[!t]
  \centering
  \includegraphics[width=1\linewidth]{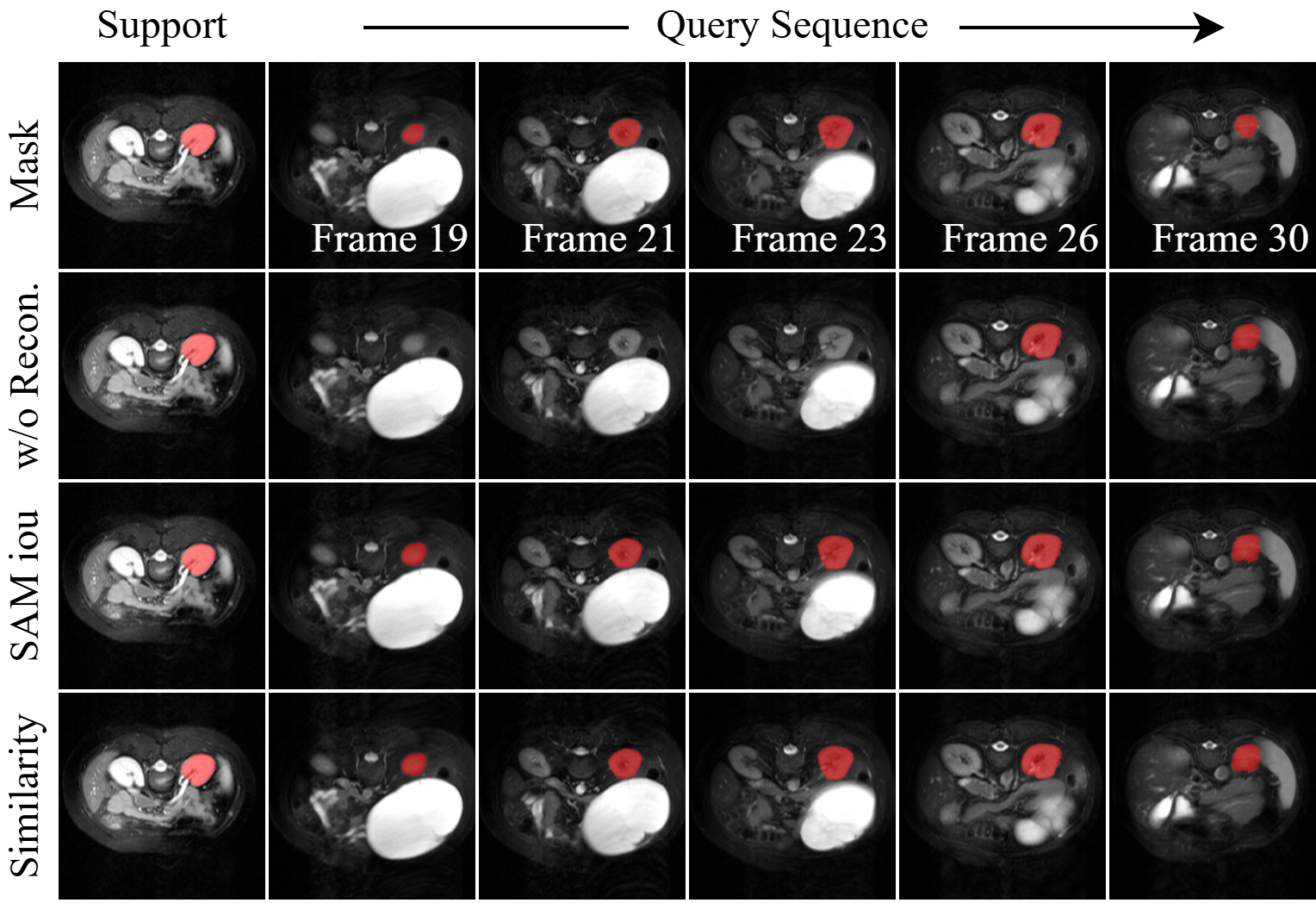}
\caption{Qualitative visualization of distractor-aware bidirectional path reconstruction. We illustrate a challenging case where a strong distractor persistently suppresses the true anatomical target in the early frames of a sequence.}
  \label{fig:ab_rs}
\end{figure}

We visualize a challenging case in Figure \ref{fig:ab_rs}, which demonstrates that the strategy of directly outputting the initial path suffers from severe temporal incompleteness. Specifically, when strong distractors persistently suppress the true anatomical target in the early frames of a sequence, the generated path may only successfully capture the target starting from the middle or later frames. Bidirectional reconstruction naturally and effectively resolves this issue; by propagating reliable anatomical cues backward, it successfully reconstructs the missing true targets in the early sequence, thereby ensuring the completeness and temporal coherence of the segmentation results.

\section{Evaluation Protocol for MLLM-Based Agent Baselines}

All MLLM-based agent baselines are evaluated in a zero-shot manner,
without task-specific fine-tuning on the evaluated FSMIS datasets. To
ensure a consistent comparison, all methods receive exactly the same
textual prompt: \textit{``Find the $<$target name$>$ in the image,
which represents the anatomical name.''} Here, $<$target name$>$ is
replaced by the name of the anatomical structure to be segmented, such
as \textit{liver}, \textit{spleen}, \textit{left kidney}, or
\textit{right ventricle}.

\paragraph{CoT-RVS.}
CoT-RVS is originally designed for zero-shot referring video object
segmentation. We treat each medical image sequence as an ordered
slice sequence and directly apply its video segmentation pipeline.
In our evaluation, we replace its original MLLM
backbone with Qwen3.7-Max.

\paragraph{IBISAgent.}
IBISAgent is designed for zero-shot evaluation on
single-image medical segmentation and does not provide key-slice
selection or sequence-level mask propagation. To adapt it to the
medical image sequence setting, we manually select the middle slice
of the target-containing range as its input. This setting provides
the agent with a representative slice in which the target is
present, thereby avoiding additional performance degradation caused
by the absence of a key-slice selection mechanism. The agent first
produces a segmentation mask for the selected slice. The resulting
mask is then used as the initialization for SAM2 and propagated
bidirectionally across the query sequence to obtain the final
sequence-level prediction. Its officially released pretrained
weights remain frozen throughout evaluation.

\section{More Ablation Study}
\subsection{Effect of the Number of Anchors}

\begin{figure}[!t]
  \centering
  \includegraphics[width=1\linewidth]{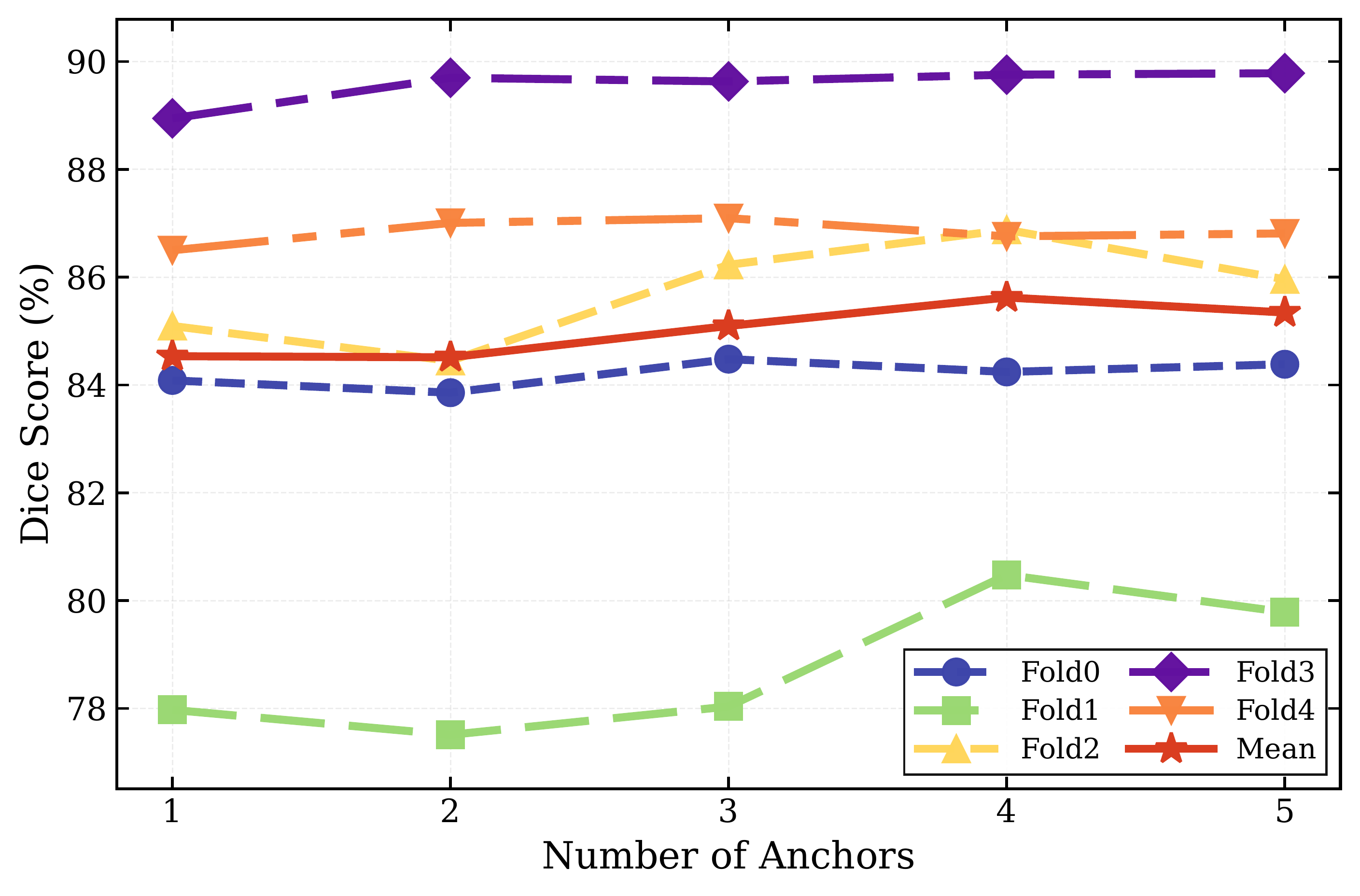}
\caption{Impact of the reconstruction anchor quantity on the final segmentation.}
  \label{fig:ab_anchor}
\end{figure}

We further analyze the influence of the number of reconstruction anchors. As shown in Figure \ref{fig:ab_anchor}, the performance improves as the number of anchors increases from 1 to 4, reaching the best mean Dice of 85.62\%. This suggests that too few anchors provide insufficient anatomical cues, while multiple high-confidence anchors improve the stability of bidirectional propagation. When the number of anchors further increases to 5, the performance slightly drops to 85.35\%. Since anchors are selected according to their similarity to the support prototype, using too many anchors may introduce lower-ranked and less reliable predictions into memory, thereby adding noise to reconstruction. Therefore, we set the default number of anchors to 4.

\end{document}